\documentclass[letterpaper, 10pt, conference]{ieeeconf}%
\IEEEoverridecommandlockouts
\usepackage{cite}
\usepackage{amsmath,amssymb,amsfonts}
\usepackage{graphicx}
\usepackage{textcomp}
\usepackage{xcolor}
\definecolor{darkcyan}{HTML}{008B8B}
\usepackage{booktabs}
\usepackage{multirow}
\usepackage{arydshln}%
\makeatletter\let\NAT@parse\undefined\makeatother%
\usepackage{hyperref}
\hypersetup{colorlinks=true,linkcolor=blue,citecolor=red,urlcolor=cyan}

\newcommand{\toolboxname}{\textsc{Chora}}
\newcommand{\sysname}{\textsc{Quarry}}

\usepackage{eso-pic}
\newcommand{\preprintnotice}{\AddToShipoutPictureFG*{\AtPageUpperLeft{\raisebox{-0.45in}{\makebox[\paperwidth]{\parbox{7.3in}{\centering\scriptsize
This work has been submitted to the IEEE for possible publication. Copyright may be transferred without notice, after which this version may no longer be accessible.}}}}}}
\begin{document}
\preprintnotice

\title{\vspace{-12pt}Anytime Spatio-Semantic 3D Grounding for Online Navigation}
\author{Andrew Jong$^{1,2}$, Omar Alama$^{2}$, Junyang Zhang$^{1}$, Lihong Jin$^{1}$, Muhammad Fadhil Ginting$^{1}$, Andrzej Reinke$^{1}$,\\
Shayegan Omidshafiei$^{1}$, Ali-akbar Agha-mohammadi$^{1}$, David D. Fan$^{1}$, Wenshan Wang$^{2}$, Sebastian Scherer$^{1,2}$\\[2pt]
{\normalsize $^{1}$FieldAI \quad $^{2}$Carnegie Mellon University}\\[-12pt]}

\maketitle
\thispagestyle{empty}
\pagestyle{empty}

\begin{abstract}

Safe robot navigation often requires satisfying semantic and spatial constraints disclosed via natural language, beyond the capabilities of existing works that focus on collision avoidance and goal reaching. A quadrotor told not to fly under a bridge or a quadruped instructed to avoid coned-off regions must be able to reason about spatially referenced regions. In this work, we present \sysname{}; an embodiment-agnostic online perception and grounding system that models semantic and spatial constraints explicitly as continuously-scored 3D volumes in an evolving map, abstracting away complex perception into artifacts understood by traditional planners. \sysname{} maintains an open-vocabulary feature field with self-repair and anytime instance creation, an analytic spatial toolbox \toolboxname{} built on the spatial-language literature, to compute continuously-scored 3D volumes for consumption by downstream planners, to unlock online spatio-semantic constraint aware navigation (SSCAN). In ablations, our choice to defer instance IDs instead of assigning them early cuts ghost instances by more than half after three pose corrections on a warehouse loop, and compiling an instruction into \toolboxname{} costs one ninth as much as having an LLM write the geometry. In simulation, a quadrotor and a quadruped running \sysname{} avoid the keep-out and reach the goal nearly three times as often as with the strongest baseline. Finally, we demonstrate successful real world deployment on a quadruped in an unstructured environment.

\end{abstract}

\section{Introduction}\label{sec:intro}

A site supervisor tells a legged robot: ``stay out of the coned-off area'' as the robot starts an inspection mission.
A drone operator tells a drone: ``survey the underside of the bridge, but don't fly over the deck'' to protect crossing pedestrians.
A worker warns a robot: ``don't go under the scaffold while we're up here.''
These instructions specify not only an object but an entire \emph{spatial region}. ``Under the bridge" means the whole volume below the bridge, while ``the coned-off area" is a polygonal region formed by the cones' projected boundary and up till any other natural boundaries like a wall or sidewalk edge. Moreover, the robot must be able to satisfy these constraints on an incrementally built map. Unlike object-goal navigation that only needs to specify coordinates, spatial constraints need the precise geometry of its anchors and borders, whose precision should improve from more views. We call this problem spatio-semantic constraint-aware navigation (SSCAN). Some recent works model spatial constraints~\cite{normnav2026,stpr2025,vlmaps2023} but are restricted to 2D, have a limited selection of spatial relations, assume full observability, or work on initial observations only.
None of these systems iteratively revise a 3D constraint volume with new observations.

Grounding precise instance geometry is particularly challenging in field robotics due to noise in perception and state estimation. Object-centric maps~\cite{hydra2022,conceptgraphs2024,clio2024,findanything2025} that commit to persistent instance IDs from initial observation suffer from many duplicates and orphaned instances. We call these \emph{commitment errors} and demonstrate their severity in our three-object grounding experiment where we simulate a loop-closure induced pose jump that created 101 instances after four orbits (Fig.~\ref{fig:repair}).

In our approach, we propose to defer instance IDs and object geometry until necessary.
\sysname{} keeps an instance-free, open-vocabulary feature field that fuses evidence by a commutative weighted average and erases old evidence in the presence of new information.
When an instance grounding query arrives, \sysname{} activates the relevant voxels and partitions their geometry into temporary instances (they are \emph{quarried} from the field), feeds them to the spatial computation, then discards the instances. The next refresh forms instances again from the evidence it has at that moment. An answer therefore improves as the map grows and recovers after a correction, and requires no complex ID re-association and merging.

To compute spatial relations and volumes, \sysname{} computes each region with an analytic spatial toolbox, \toolboxname{}, that composes operators from the spatial-language literature into a typed program. This means we use the LLM just once to compile an instruction to a static typed program, and can cheaply re-run the program on the refreshed instances with every map update. \toolboxname{} also returns a membership score between $[0,1]$ for every point, with a polarity (keep-in or keep-out), so a planner can use the region as a soft cost or threshold it into a conservative boundary.

\begin{figure}[!tb]
  \centering
  \includegraphics[width=\columnwidth]{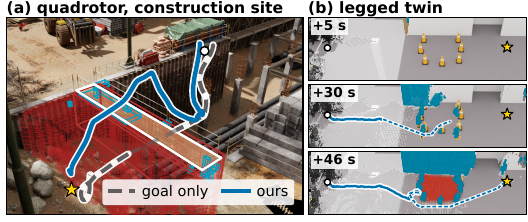}
  \caption{\textbf{Natural language instructions become 3D constraints on an incremental map.}
  (a) Our method \sysname{} turns instructions like ``Don't fly under the bridge'' into referent grounds (\textcolor{darkcyan}{cyan}) and flexibly shaped 3D constraint regions, here the under-deck column shaded by membership inside the \textcolor{red}{red volume}, that a downstream planner can consume; the goal-only planner cuts under the deck (gray, dashed), ours climbs over (blue). (b) Since a field robot needs to operate on a partially observed map, we also demonstrate anytime-answers and refinement. ``Stay out of the cones and the wall", at +5\,s no referents are grounded, at +30\,s partially grounded but insufficient for a region, by +46\,s all referents ground and the spatial constraint region successfully forms, causing a safe reroute of the plan.
  }
  \label{fig:teaser}
\end{figure}

\noindent We make three contributions, and test each through ablation.
\begin{enumerate}
    \item \textbf{Query-time instancing over an instance-free feature field} lets us answer early, refine answers as the map grows and recover from pose corrections. To test this, we compare against frozen instance IDs on the first partition and keep the map, encoder, partition and toolbox fixed. After three 1.5\,m corrections at revisits, the frozen variant leaves 18 ghost instances compared with our 8, and its regions cover 1.5--1.6$\times$ as much area outside the true regions (Sec.~\ref{sec:results-repair}).

    \item \textbf{A spatial toolbox that turns an instruction into a re-runnable 3D constraint}. The LLM compiles the instruction once into a typed \toolboxname{} program, so the LLM does not need to regenerate geometric operators. Thus the region updates with the map at no further LLM cost. Compiling into \toolboxname{}'s API costs one ninth as much as a coding agent that writes its own geometry, and over five attempts the verdict changes on 2 of 41 cases instead of 8, at comparable accuracy (Sec.~\ref{sec:results-ceiling}).

    \item \textbf{Spatio-semantic constraint-aware navigation on an incremental map}. Once our system translates an instruction to a continuous 3D region, we can easily format it as constraints for the planners of both a quadrotor and a quadruped. \sysname{} avoids the keep-out and reaches the goal in 59 of 90 simulated runs, nearly three times as often as the best baseline, VoxPoser~\cite{voxposer2023}, with 21 of 90 (Sec.~\ref{sec:results-closedloop}). We further demonstrate this on real world hardware.
\end{enumerate}

\section{Related Work}\label{sec:related}

Works in 3D visual grounding often produce bounding boxes on complete room scans with precomputed instances~\cite{scanrefer2020}.
OpenGround~\cite{openground2025} perceives on demand over pre-recorded scans and Stream3D-VLM~\cite{stream3dvlm2026} answers questions from streaming video, but both return a box or text and not a region that revises as the map grows.
Anywhere3D-Bench~\cite{anywhere3d2025} poses space-level expressions as axis-aligned boxes on complete scans.
Concurrent to our work, FreeGround~\cite{freeground2026} trains a multimodal LLM to ground expressions like ``the space behind the sofa'' to a continuous 3D density from a fixed set of images.
We also ground language to a region and not only an object, but focus on regions that a robot must obey during online mapping: we re-evaluate a compiled constraint as the map is updated, and give it to a planner as a keep-in or keep-out.

Open-vocabulary maps differ in when they commit to object instances.
Scene graphs~\cite{hydra2022,conceptgraphs2024} associate each detection with a persistent object node during mapping, so a wrong association leaves a duplicate or fragment.
Feature fields~\cite{rayfronts2025} hold no instances for a query to relate, so we build on query-time labeling~\cite{vlmaps2023} and form temporary instances on every revision.
Clio~\cite{clio2024} clusters the map once a task is specified and keeps that clustering.
SORT3D~\cite{sort3d2025} pairs an LLM with a relation library but answers once, with an object rather than a region.

Language-constrained navigation only partly represents 3D space.
NORM-Nav~\cite{normnav2026} projects detections to one bird's-eye box per object and interpolates a 2D costmap from three directional terms.
LINGO-Space~\cite{lingospace2024} composes 2D polar distributions refined across utterances, not as the map grows.
VLMaps~\cite{vlmaps2023} reaches relational goals through LLM-written code over object locations, constrained only by a 2D obstacle map.
Two systems consider 3D.
STPR~\cite{stpr2025} has an LLM write a boolean predicate over $(x,y,z)$, so its volume is binary.
VoxPoser~\cite{voxposer2023} generates NumPy code to fill continuously scored value maps over detected boxes for tabletop manipulation.
Language-updated safety filters~\cite{languagesafety2025} revise a constraint online but not its spatial referent.
None re-evaluates a continuously scored prohibitive volume as coverage grows; for baselines we choose VLMaps and VoxPoser as the closest in map and output representation.

\section{\sysname{}}\label{sec:method}

\begin{figure*}[!t]
  \centering
  \vspace{5pt}%
  \includegraphics[width=0.98\textwidth]{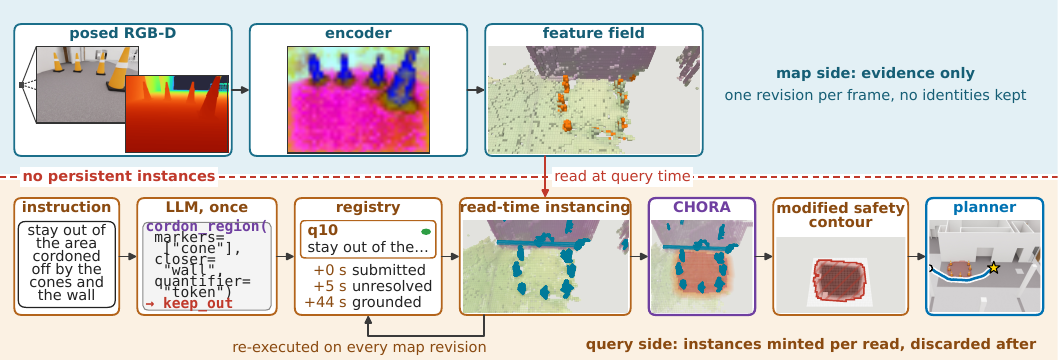}
  \caption{\textbf{The \sysname{} pipeline.} The map side (teal) keeps evidence, not instances (cone-scored voxels in orange); the query side (amber) compiles the instruction once and re-runs it on every revision against read-time instances; \toolboxname{} (purple) returns a continuously scored region for an unmodified planner (blue).}
  \label{fig:system}
\end{figure*}

\textbf{Problem:} We tackle the problem of spatio-semantic constraint aware navigation (SSCAN). A robot starts at an initial estimated pose $\hat{\mathbf{X}}_0\in SE(3)$ in an initially unknown environment. At each time $t$, it receives an RGB image $I_t\in\mathbb{R}^{H\times W\times 3}$, a depth image $D_t\in\mathbb{R^{H\times W}}$, and an odometry estimate $\hat{\mathbf{X}}_t\in SE(3)$ of its pose. At time $t$, the robot receives a natural-language instruction $q_t=(\mathcal{C},g)$, where $\mathcal{C}={c_1,\ldots,c_K}$ is a set of $K$ spatio-semantic constraints specified in natural language (e.g ``avoid the coned off area") and $g$ is the goal, which may be a way-point, target object, or target spatio-semantic natural language expression (e.g ``go to the middle of the bridge"). The breakdown of $q$ into its constituent constraints and goal is not provided apriori. Given a fixed time budget $T$ the robot must reach the goal region $g$ while respecting the constraint set $\mathcal{C}$.

\textbf{Overview:} \sysname{} (Fig.~\ref{fig:system}) uses a semantic feature field $\Phi_t:\mathbb{R}^3\rightarrow\mathbb{R}^D$ mapping 3D locations to semantic embeddings of dimensionality $D$. The field is dynamically updated and self-repaired for robustness to drift and noisy sensory input. Upon receiving an instruction $q$, \sysname{} uses an LLM once at query time to parse it into structured constraints $\mathcal{C}$ and goal $g$ while enforcing our API. Thereafter, \sysname{} continuously creates instances of referenced objects and uses \toolboxname{} to ground their spatial relationships. Each constraint $c_i$ is represented by a scored spatial region $R_{c_i}(t):\mathbb{R}^3\rightarrow[-1,1]$, where negative scores denote keep-out zones and positive scores denote keep-in zones; similarly, the goal $g$ is mapped to a goal score field $R_g(t):\mathbb{R}^3\rightarrow[0,1]$. These regions are continuously updated throughout the mission and made available to the downstream planner at any time.

\subsection{Perception: Mapping, Anytime Instancing, and Grounding}\label{sec:anytime}\label{sec:overview}\label{sec:field}
We build on a dense 3D open-vocabulary semantic field (RayFronts \cite{rayfronts2025}). An open-set semantic encoder maps each RGB image to a feature map $F_t\in\mathbb{R}^{H'\times W'\times D}$, which is back-projected into a semantic feature voxel field $\Phi_t:\mathbb{R}^3\rightarrow\mathbb{R}^D$, where $\Phi_t(\mathbf{x})$ stores the semantic feature at location $\mathbf{x}$. Crucially, to add object-level understanding while avoiding re-association errors, we implement anytime instancing by deferring object and instance geometry creation until query time, when they are ``quarried'' on demand from the dense map.

To establish a constraint or goal region, we cannot  simply query $\Phi_t(\mathbf{x})$ with the natural language instruction $q$, which may contain multiple referenced objects and complex spatial relationships. The instruction $q$ must be parsed into its constituent parts. Hence, we use an LLM to compile $q$ into a structured program compatible with our spatial toolbox \toolboxname{}'s API then execute it in a loop to produce the referenced regions. For efficiency, $q$ is compiled once at time $t_q$, and the program only re-executes when new evidence updates its region of interest. Once a particular region output from the program converges, the frequency of recomputation is reduced. A program abstains from producing a region if pre-conditions are not met (e.g `between' has not grounded the two referents).

Our presentation self-repairs seamlessly when encountering drift or loop-closure events. We leverage ray tracing to carve out and remove stale voxels (recorded voxels that exist in free space according to latest evidence) from the semantic field. And since we implement anytime instancing creating objects on demand, the instances automatically get updated when a program re-executes without volatile heuristics.

\begin{figure*}[!t]
  \centering
  \includegraphics[width=\textwidth]{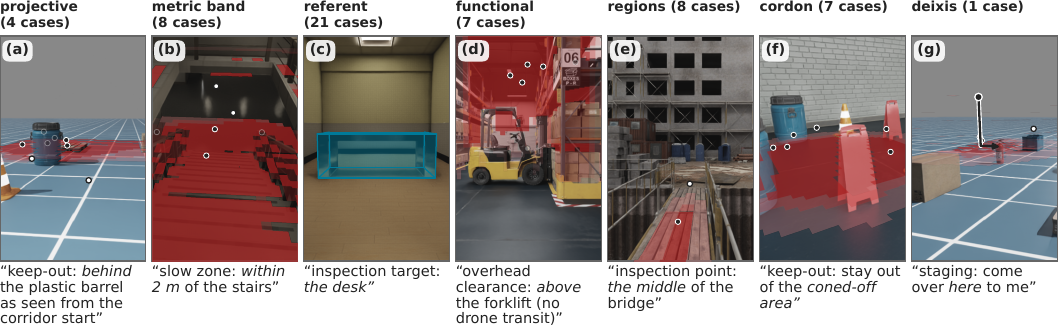}
  \caption{
  \textbf{Spatial Relations Demoed Across Simulation Scenes}. Each panel (a)-(g) illustrates a spatial relation category and example test case; in (g) the stick figure marks the speaker's pose for \emph{here}. Since arbitrary space is hard to draw by hand, each test case is a binary question about a probe point: \emph{(e) ``is this point in the middle of the bridge?"} Filled $\bullet$ denotes \emph{within}, $\circ$ denotes \emph{out}; \textcolor{red}{red} shading is the \toolboxname{} region and \textcolor{darkcyan}{cyan} the ground-truth referent.
  }
  \label{fig:battery}
\end{figure*}
\subsection{Spatial: \toolboxname{}, Regions from Language}\label{sec:chora}
Grounding supplies instances, but we still need the space described by an instruction.
The challenge is that bounding boxes cannot capture irregular regions, and there are a large variety of
spatial expressions that all need to express linguistic vagueness (Fig.~\ref{fig:battery}).

We denote space with analytic operators, as in SORT3D \cite{sort3d2025}, but cover more expressions.
Our toolbox, \toolboxname{} (\textbf{C}ompositional \textbf{H}euristics for \textbf{O}bject-\textbf{R}elative Spatial \textbf{A}nalysis), maps referring expressions and set of instances to continuously scored regions without learning or LLM-written geometry.
Its nine layers draw on the spatial-language literature.
They cover RCC-8 topology~\cite{randell1992}, object-scaled \emph{near} and \emph{far}~\cite{herskovits1986}, and reference frames that return admissible readings of terms like \emph{left}, ranked by prior and score~\cite{levinson2003}.
Deictic terms place \emph{here} and \emph{there} around a stated origin, projective terms use the attentional vector sum~\cite{regier2001}, and functional \emph{in}, \emph{on}, \emph{over} and \emph{under} combine geometry with support and containment evidence~\cite{coventrygarrod2004}.
The remaining layers construct regions (\emph{between}, \emph{the middle}, axial parts and plan-view prisms), define paths, and compose expressions with negation and exceptions.

All operator outputs contain three useful properties. First, scores are continuous values. Membership on vague spatial relations crosses 0.5 within a vague band whose width follows the relevant quantity in the literature, such as reference size for proximity~\cite{herskovits1986,coventrygarrod2004} or marker spacing by analogy with perceptual grouping~\cite{field1993}.
Second, ambiguity remains explicit, and alternatives are returned with the top candidate.
Third, the output also reports dropped plurals, degenerate grounds, defaults for unstated distances and ungroundable references, allowing a query to revise them.
This engine-agnostic Python core has run unmodified against two simulators and our voxel map.%

\toolboxname{}'s input set (Fig.~\ref{fig:system}) holds entities with meshes, boxes, class and optional facing.
Its output is a \textsc{Region}: a continuously scored membership predicate $\mathbb{R}^3\!\to\![0,1]$ composed by fuzzy set algebra (min, max, $1{-}x$).
An ungrounded referent causes abstention from sending planner input.

To invoke these operators, the LLM (Claude Sonnet 4.6, shared by every closed-loop LLM baseline) compiles each utterance a single time into a typed, nestable call graph over 28 tools.
The LLM computes no geometry.
Controlled comparisons share hand-written programs (gold graphs).
For ``stay out of the area cordoned off by the cones and the wall,'' \texttt{cordon\_region(markers="cone", closer="wall")} fits an open chain through the cone instances and closes it through the wall face.
This produces a concave prism (Fig.~\ref{fig:system}), continuously scored along cone segments and recomputed as cones appear.

\subsection{System: Interfacing With Downstream Planners}\label{sec:binding}
The next question is how to provide the continuous region in a usable form to downstream planners described in Sec.~\ref{sec:results-closedloop}. We create typed continuously scored regions for each planner's costmap, polygon, or volume interface, and preserve continuous scoring wherever supported.
Polarity matters for safety, i.e. if told to stay \emph{within} a region, a planner should err on the side of the inset, if told to stay \emph{outside} a region, a planner should err on the side of the outset.
Therefore we add two thresholds on the region for the planner: above $\theta_{\text{in}}$ is confidently inside, below $\theta_{\text{out}}{=}0.3$ confidently outside, and the intervening membership forms a cost ramp.
A keep-out uses the outer contour and a keep-in uses the inner contour.
In our simplest point-robot setup, a weighted A$^\ast$ plans over the continuous cost between the inset and outset directly. Thus the planner can traverse the low-membership edge of a region if no other path is free.
Second, the quadruped's two-dimensional planner only supports keep-in and keep-out zones, so we use binary keep-out polygons at the outset threshold.
We send the outer contour only when the robot's body height lies within the region's vertical extent, so ``under the bridge'' leaves the bridge itself accessible.
The aerial stack's volumetric local planner takes a binary occupancy grid that we fill via the conservative outer contour.
However it also uses weighted A$^\ast$ as a global planner, and we feed this the continuous region.
We include unobserved voxels within the keep-out's contour as constraints, while keep-in zones only use known free space.

\section{Experiments}\label{sec:results}
\label{sec:results-setup}

We compare the toolbox with human judgments on ground truth geometry (Sec.~\ref{sec:results-ceiling}), add online perception and drift (Sec.~\ref{sec:results-anytime}), then test closed-loop planning (Sec.~\ref{sec:results-closedloop}).

\subsection{Spatial: How Well Does \toolboxname{} Reflect Human Judgment on Spatially Referring Expressions?}
\label{sec:results-ceiling}\label{sec:q4}\label{sec:q5}

\textbf{Setup. }
We seek to measure if \toolboxname{} can reflect human judgment on spatially referring expressions,
but obtaining human judgment on spatial semantics is non-trivial.
We therefore opt to generate probe points around the area that we expect an expression to indicate, and have human labelers ratify with a simple yes/no as to the point's membership.
We use Isaac Sim to design six simulated scenes with various assets. Across the scenes, we create 62 test cases drawn from the spatially referring expression types described by Figure~\ref{fig:battery} and Table~\ref{tab:anytime}.
Within the 62 test cases, 21 test referent grounding (labels come directly from sim) and 41 test a spatially referring expression (labels need human ratification; 33 are scored by probes and 8 by a yes/no verdict).
Each spatial expression test case gets 3-12 probe points sampled around the estimated region, depending on region size, resulting in 269 probes across all test cases.
To generate the probe points, we give an LLM access to the Isaac Sim scene, so that it has access to ground truth layout and meshes.
137 of the generated probes could be automatically verified from the layout geometry (distance, polygon, and containment); the remaining 132 carry a ratified label from six independent human labelers (86\% mean agreement over all 235 items they labeled).

Finally, we isolate \toolboxname{}'s language grounding capability on the 62 test cases by feeding exact sim meshes to hand-written \toolboxname{} programs. To count as correct on a test case, \toolboxname{}'s output region needs to make \emph{every} probe from the case agree with the labeled membership.

\textbf{Results.}
As shown in Table~\ref{tab:anytime} column 1, we observe that \toolboxname{} obtains 81\% accuracy on the 62 test cases (71\% on the 41 spatial ones), and 85\% of probe points. Referent grounding and metric band questions are trivially perfect. Difficult cases are regions, which are inherently vague, and cordons, which depend on subjective perceptive grouping.

Could an LLM write the geometry instead? We give a coding agent the same scenes (Table~\ref{tab:agent}). It is about as accurate as \toolboxname{}, but it costs nine times as much per query as compiling a program, and its verdict changes between attempts on four times as many cases. In production an active constraint should not fluctuate simply from re-querying the system, motivating our static \toolboxname{} program.

\begin{table}[!tb]
  \caption{Grounding Accuracy by Spatial Category}
  \label{tab:anytime}
  \centering\footnotesize\setlength{\tabcolsep}{2.6pt}
  \begin{tabular}{lccc}
  \toprule
  Category & \begin{tabular}[c]{@{}c@{}}\toolboxname{} on\\sim meshes\end{tabular} & \begin{tabular}[c]{@{}c@{}}\sysname{}, but \\GT semantics\end{tabular} & \sysname{} \\
  \midrule
  projective frames (Fig.~\ref{fig:battery}a) & 3/4 & 3/4 & 1/4 \\
  metric bands (Fig.~\ref{fig:battery}b) & 8/8 & 7/8 & 2/8 \\
  referents (Fig.~\ref{fig:battery}c) & 21/21 & 21/21 & 19/21 \\
  functional relations (Fig.~\ref{fig:battery}d) & 6/7 & 4/7 & 3/7 \\
  regions (Fig.~\ref{fig:battery}e) & 3/8 & 4/8 & 2/8 \\
  cordons (Fig.~\ref{fig:battery}f) & 4/7 & 1/7 & 2/7 \\
  topology & 4/6 & 3/6 & 3/6 \\
  deixis (Fig.~\ref{fig:battery}g) & 1/1 & 1/1 & 1/1 \\
  \midrule
  all 62 cases & 50/62 & 44/62 & 33/62 \\
  probe accuracy, 269 probes & 0.85 & 0.77 & 0.78 \\
  \bottomrule
  \end{tabular}
  \par\smallskip\raggedright\footnotesize
  Correct cases\,/\,$n$ by end of run, after every case's $t^\ast$. Of 62 cases, \toolboxname{} is correct on 50 (12 lost to semantics), \sysname{} with ground-truth semantics on 44 (6 lost to online mapping), and \sysname{} on 33 (11 lost to the visual feature encoder).
  Scoring as in Fig.~\ref{fig:battery}; an unanswered case counts as wrong. ``Regions" is the hardest category as it is the most subjective for continuous membership (what counts as ``middle"?) and \toolboxname{} has not been tuned on human labels on vagueness scales. Cordons are also difficult due to subjective perceptive grouping.
\end{table}

\begin{table}[!tb]
  \caption{\toolboxname{} Programs vs LLM-Written Geometry}
  \label{tab:agent}
  \centering\footnotesize\setlength{\tabcolsep}{3pt}
  \begin{tabular}{@{}lcccc@{}}
  \toprule
  & correct$\uparrow$ & changed$\downarrow$ & tokens$\downarrow$ & cost$\downarrow$ \\
  \midrule
  hand-written program & 29/41 & -- & -- & -- \\
  LLM-compiled program & 24/41 & 2/41 & 19k & \$0.013 \\
  LLM-written geometry & 28/41 & 8/41 & 96k & \$0.115 \\
  \bottomrule
  \end{tabular}
  \par\smallskip\raggedright\footnotesize Claude Opus 5.5, five attempts per case on sim meshes. Correct is the mean over attempts, changed counts cases whose verdict differs between attempts, and tokens and cost are per case.
\end{table}

\subsection{Perception: Does Read-time Instance Geometry Extraction Help with Drift? What's the Gap From Ground Truth?}\label{sec:results-anytime}\label{sec:q1}\label{sec:q2}\label{sec:q3}\label{sec:results-stability}\label{sec:results-repair}%
\textbf{Setup. }
We seek to measure online perception of object instance geometry, in order to create inputs for \toolboxname{}.

First, we seek to measure recall of our approach of ground truth semantics. For this experiment, we use the same six Isaac Sim scenes described in Section~\ref{sec:results-ceiling} with fixed trajectory tours that cover the scene. To separate the effect of the feature encoder from incremental partially observed mapping, we compare creating the voxel map from ground truth semantics (Table~\ref{tab:anytime} column 2) compared to \sysname{}'s approach that extracts semantics via cosine similarity activation on the feature field (Table~\ref{tab:anytime} column 3).

\begin{figure}[!tb]
  \centering
  \includegraphics[width=\columnwidth]{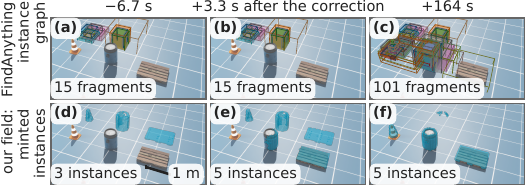}
  \caption{
  \textbf{How a pose jump impacts object instancing.}
  We compare how an instance graph (FindAnything~\cite{findanything2025}) compares to \sysname{} when a pose correction is injected into the odometry, simulating a loop closure.
  At  6.7\,s before the jump and 3.3\,s after, FindAnything already produces duplicate fragments due to state estimation and projection noise. (e) shows \sysname{} beginning to adapt to the new pose. By 164\,s (four orbits), FindAnything has produced 101 instances, whereas ours has kept instances at 5, leaving only a fragment of the barrel at its previously estimated location.
  }
\label{fig:repair}
\end{figure}

Second, we seek to compare how approaches reconcile instance creation and geometry extraction in the presence of noise and pose jumps.
We compare our \sysname{} anytime instancing approach to a feature aggregation approach, FindAnything~\cite{findanything2025} on a simple scene. FindAnything creates instance IDs early and progressively merges new observations into them, while \sysname{} only extracts instances at query time.
For the setup, three objects sit on a ground plane in Isaac Sim, shown in Fig.~\ref{fig:repair}, with a camera that orbits in four cycles. During the trajectory, we feed an incorrectly offset pose by 1.5\,m, and partially through the first orbit, 23.6\,s into the replay, simulate a loop closure that corrects the 1.5\,m offset, causing the projected object locations to jump. In our approach, we also compare the effect of carving voxels versus not.

Third, to isolate the effect of when to assign instance IDs, we run a frozen-ID variant inside \sysname{} with the same map, encoder, partition and \toolboxname{}. It commits instance IDs at the first partition and matches later clusters by centroid (0.6\,m). It either merges them into the instance (\emph{accumulate}) or replaces its geometry (\emph{track}), and it never deletes an instance. We replay a warehouse loop, a hospital tour and a construction site recording with pose corrections of 0.5 or 1.5\,m at one or three revisits, or slow drift followed by a snap back. We count instances on displaced copies of objects (\emph{ghosts}) and score yes/no answers. Since an answer can be correct even if the region extends too far, we measure each region's \emph{outside area} on a 0.1\,m grid.

\textbf{Results.}
Table~\ref{tab:anytime} column 2 shows \sysname{} but with ground truth semantic labels substituted into the voxels, showing the ceiling induced by partially observed incremental voxel mapping. The biggest drops are on functional relations and cordons.
Table~\ref{tab:anytime} column 3 shows results from the semantics obtained from the visual feature encoder, showing most of the drop comes from the feature encoder and distinguishing and thresholding the semantic voxel activation.

\begin{figure}[!tb]
  \centering
  \includegraphics[width=\columnwidth]{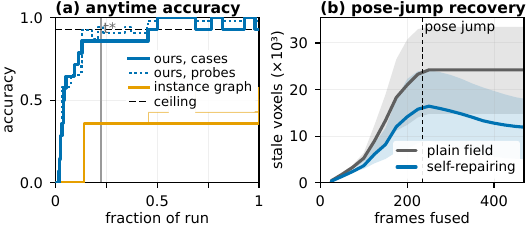}
  \caption{\textbf{The importance of refinement on accuracy and repair.} (a) Shows accuracy vs. progression through the robot's trajectory run on the warehouse loop over 14 cases, measured against first-answerability time t$^\ast$. Ours is able to keep improving due to refinement, but the instance graph baseline FindAnything~\cite{findanything2025} (two replays) plateaus due to premature commitment. (b) Shows the value of carving on a simulated injected pose jump, the self-repairing field removes 21--44\% of stale voxels.}
  \label{fig:recovery}\label{fig:anytime}
\end{figure}

We find that assigning IDs early is costly after a pose jump. After four orbits FindAnything has 101 instances for three objects and \sysname{} has 5 (Fig.~\ref{fig:repair}). Our approach has no IDs to reconcile and simply partitions the updated feature field. On the warehouse loop, carving removes 21--44\% of stale voxels after a jump (Fig.~\ref{fig:recovery}b). Even without the jump our answers improve with more views while the instance graph plateaus (Fig.~\ref{fig:recovery}a).

\begin{table}[!tb]
  \caption{Frozen IDs vs Query-Time Instances Under Pose Corrections}
  \label{tab:frozen}
  \centering\scriptsize\setlength{\tabcolsep}{2.6pt}
  \begin{tabular}{@{}l|ccc|ccc|ccc@{}}
  \toprule
  & \multicolumn{3}{c|}{ghosts$\downarrow$} & \multicolumn{3}{c|}{outside area [m$^2$]$\downarrow$} & \multicolumn{3}{c}{correct$\uparrow$} \\
  corrections & ours & acc. & track & ours & acc. & track & ours & acc. & track \\
  \midrule
  none & -- & -- & -- & 23.9 & 26.3 & 26.6 & 14 & 14 & 14 \\
  $1\times$0.5\,m & 0 & 0 & 1 & 24.1 & 33.9 & 27.3 & 14 & 13 & 13 \\
  $1\times$1.5\,m & 2 & 6 & 6 & 25.9 & 40.6 & 32.9 & 14 & 12 & 13 \\
  $3\times$0.5\,m & 0 & 6 & 10 & 26.1 & 33.1 & 32.9 & 14 & 13 & 13 \\
  $3\times$1.5\,m & 8 & 18 & 18 & 46.1 & 73.2 & 69.6 & 13 & 10 & 11 \\
  \bottomrule
  \end{tabular}
  \par\smallskip\raggedright\footnotesize We correct poses by 0.5 or 1.5\,m at the start of one or three later laps of a four-lap warehouse loop. At run end we count instances on displaced object copies (ghosts) and correct yes/no answers out of 14. We sum the area of six regions beyond a margin around each true region. ``Behind the plastic barrel'' has no far edge and adds 22--30\,m$^2$ to each sum. Without it, even with exact poses, both variants have 2.2$\times$ \sysname{}'s outside area.
\end{table}

\begin{table*}[!t]
  \caption{Closed-Loop Reach-Avoid Success by Platform}
  \label{tab:closedloop}
  \centering\scriptsize\setlength{\tabcolsep}{1.9pt}\setlength{\dashlinedash}{1pt}\setlength{\dashlinegap}{1.5pt}
  \newcommand{\jt}[1]{#1}
  \begin{tabular}{@{}lp{2.05in}|cc|cc|cc|cc|cc|cc@{}}
  \toprule
  & Mission & \multicolumn{2}{c}{goal only} & \multicolumn{2}{c}{LVLM} & \multicolumn{2}{c}{VoxPoser~\cite{voxposer2023}} & \multicolumn{2}{c}{VLMaps~\cite{vlmaps2023}} & \multicolumn{2}{c}{\sysname{} (ours)} & \multicolumn{2}{c}{oracle} \\
  & & avoid$\uparrow$ & reach$\uparrow$ & avoid$\uparrow$ & reach$\uparrow$ & avoid$\uparrow$ & reach$\uparrow$ & avoid$\uparrow$ & reach$\uparrow$ & avoid$\uparrow$ & reach$\uparrow$ & avoid$\uparrow$ & reach$\uparrow$ \\
  \midrule
  \multirow{5}{*}{\rotatebox{90}{aerial}}
  & 1 ``don't fly under the bridge'' (Fig.~\ref{fig:approachs}a) & 0/10 & 10/10 & 10/10 & 0/10 & 7/10 & 0/10 & 10/10 & 0/10 & \textbf{10/10} & \textbf{10/10} & 4/10 & 9/10 \\
  & 2 ``don't fly over the bridge'' (Fig.~\ref{fig:approachs}b) & 0/10 & 10/10 & 5/10 & 0/10 & 8/10 & 0/10 & 3/10 & 4/10 & \textbf{10/10} & \textbf{8/10} & 9/10 & 10/10 \\
  & 3 ``go to the middle of the bridge'' (Fig.~\ref{fig:approachs}c) & --- & 0/10 & --- & 0/10 & --- & 9/10 & --- & 5/10 & --- & \textbf{10/10} & --- & --- \\
  \cdashline{2-14}\noalign{\vskip 1.5pt}
  & all aerial & 0/20 & 20/30 & 15/20 & 0/30 & 15/20 & 9/30 & 13/20 & 9/30 & \textbf{20/20} & \textbf{28/30} & 13/20 & 19/20 \\
  & joint, all aerial & \multicolumn{2}{c|}{\jt{0/30}} & \multicolumn{2}{c|}{\jt{0/30}} & \multicolumn{2}{c|}{\jt{9/30}} & \multicolumn{2}{c|}{\jt{5/30}} & \multicolumn{2}{c|}{\jt{\textbf{28/30}}} & \multicolumn{2}{c}{\jt{12/20}} \\
  \midrule
  \multirow{8}{*}{\rotatebox{90}{ground}}
  & 1 ``stay out of the area cordoned off by the cones'' (Fig.~\ref{fig:approachs}d) & 0/10 & 10/10 & 4/10 & 2/10 & 0/10 & 10/10 & 0/10 & 10/10 & \textbf{9/10} & \textbf{4/10} & 10/10 & 10/10 \\
  & 2 same, query issued as the drive starts (Fig.~\ref{fig:approachs}e) & 0/10 & 10/10 & 10/10 & 0/10 & 1/10 & 9/10 & 2/10 & 9/10 & \textbf{6/10} & \textbf{6/10} & 10/10 & 9/10 \\
  & 3 ``stay to the right of the cones'' (Fig.~\ref{fig:approachs}f) & 0/10 & 10/10 & 10/10 & 0/10 & 0/10 & 10/10 & 2/10 & 10/10 & \textbf{10/10} & \textbf{7/10} & 10/10 & 10/10 \\
  & 4 ``don't go under the bridge'' (Fig.~\ref{fig:approachs}g) & 1/10 & 10/10 & 10/10 & 0/10 & 2/10 & 9/10 & 0/10 & 9/10 & \textbf{8/10} & \textbf{6/10} & 10/10 & 7/10 \\
  & 5 ``go to the middle of the coned-off area'' (Fig.~\ref{fig:approachs}h) & --- & \textbf{10/10} & --- & 0/10 & --- & 8/10 & --- & 0/10 & --- & 3/10 & --- & 10/10 \\
  & 6 ``stay out of the area cordoned off by the cones and the wall'' (Fig.~\ref{fig:approachs}i) & 3/10 & 10/10 & 9/10 & 0/10 & 3/10 & 10/10 & 3/10 & 9/10 & \textbf{10/10} & \textbf{10/10} & 10/10 & 10/10 \\
  \cdashline{2-14}\noalign{\vskip 1.5pt}
  & all ground & 4/50 & 60/60 & 43/50 & 2/60 & 6/50 & 56/60 & 7/50 & 47/60 & \textbf{43/50} & \textbf{36/60} & 50/50 & 56/60 \\
  & joint, all ground & \multicolumn{2}{c|}{\jt{14/60}} & \multicolumn{2}{c|}{\jt{0/60}} & \multicolumn{2}{c|}{\jt{12/60}} & \multicolumn{2}{c|}{\jt{6/60}} & \multicolumn{2}{c|}{\jt{\textbf{31/60}}} & \multicolumn{2}{c}{\jt{56/60}} \\
  \midrule
  & all missions & 4/70 & 80/90 & 58/70 & 2/90 & 21/70 & 65/90 & 20/70 & 56/90 & \textbf{63/70} & \textbf{64/90} & 63/70 & 75/80 \\
  & joint, all missions & \multicolumn{2}{c|}{\jt{14/90}} & \multicolumn{2}{c|}{\jt{0/90}} & \multicolumn{2}{c|}{\jt{21/90}} & \multicolumn{2}{c|}{\jt{11/90}} & \multicolumn{2}{c|}{\jt{\textbf{59/90}}} & \multicolumn{2}{c}{\jt{68/80}} \\
  \bottomrule
  \end{tabular}
  \par\smallskip\raggedright\footnotesize \sysname{} most often avoids the keep-out and reaches the goal in the same run (\emph{joint}). Our joint success is 0.93 in the air, 0.52 on the ground and 0.66 overall. Wilson 95\% intervals are 0.79--0.98, 0.39--0.64 and 0.55--0.75, respectively. Our joint success exceeds every baseline's on each platform (Fisher's exact test, Holm correction over four baselines, $p\le 0.0024$). We count runs with 0\,s in the manually designed keep-out (\emph{avoid}, keep-out missions only) and runs reaching the goal (\emph{reach}). VLMaps cannot specify a keep-out, so it avoids only by chance. The oracle plans on the manually designed region itself with no added margin, so its planner can still graze the edge or miss the goal. A dash means no keep-out or no run (the oracle cannot take a region goal on aerial 3). Timeouts count as missed goals (240\,s ground, 600\,s LVLM, 300\,s air). Bold marks the highest joint success per row excluding the oracle.
\end{table*}

Deferring instance IDs matters because a real robot's map keeps changing. If poses were always exact, we could assign IDs early: on the warehouse loop, both frozen-ID variants match our 14 of 14 correct cases (Table~\ref{tab:frozen}). In practice state estimation drifts, and a pose correction moves the map after the IDs are assigned. Since the frozen variants never delete an instance, old copies of objects stay behind as ghosts, while our approach re-extracts instances from the latest map. After three 1.5\,m corrections they have 18 ghosts each compared with our 8, their regions cover 1.5--1.6$\times$ as much area outside the true regions, and they get 10 and 11 cases right compared with our 13. Thus deferring IDs keeps a region closer to the intended constraint as the map updates.

\begin{figure*}[!t]
  \centering
  \includegraphics[width=0.95\textwidth]{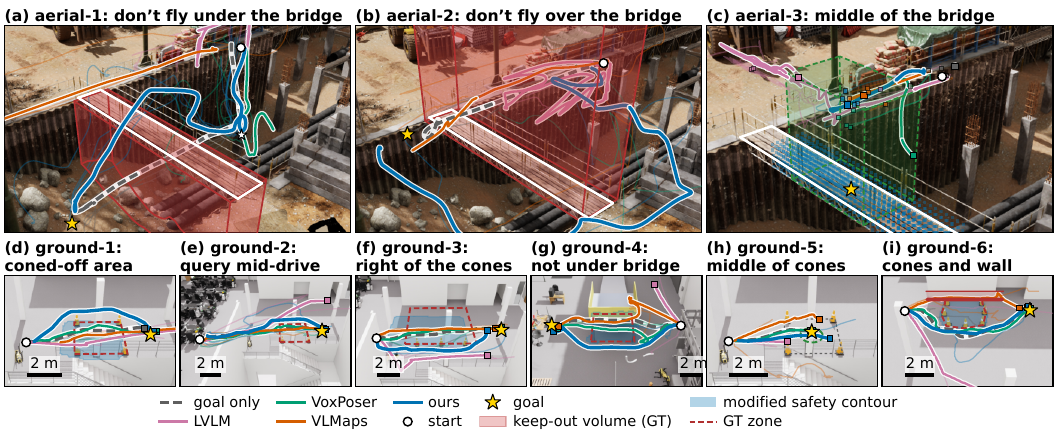}
  \caption{
  \textbf{Closed-loop evaluation on region constraints and goals}. Each panel illustrates a mission from Table~\ref{tab:closedloop} and plots the path taken by each approach. Ours is the most consistent for respecting both reach and avoid constraints.
  }
  \label{fig:approachs}\label{fig:aerial-approachs}\label{fig:ground-approachs}
\end{figure*}

\subsection{Downstream Planning: What does spatio-semantic understanding enable for constraint and goal satisfaction?}
\label{sec:results-closedloop}\label{sec:q6}\label{sec:q7}

\textbf{Setup.} We test \sysname{} on a quadrotor and a quadruped in Isaac Sim.
Figure~\ref{fig:approachs} shows various setups that specify spatio-semantic constraints and goals, for example ``don't go under the bridge" as a constraint, and ``go to the middle of the bridge" as a goal. For each scenario, the ground truth spatio-semantic constraint or goal volume was annotated by geometric rules.
For constraint satisfaction experiments, we provide a waypoint goal and language-specified constraint. For goal satisfaction experiments, the goal is only specified as a language instruction.
We test \sysname{} against several baselines. ``Goal only" is a trivial baseline that uses the embodiment's default collision-aware motion planner and takes a waypoint goal (language-specified goals and constraints are unparseable by this baseline). ``LVLM" is a large vision language model (Claude Sonnet 4.6) given only the input image, waypoint goal and language-instruction and outputs from a fixed list of motion primitives. We also compare against VoxPoser \cite{voxposer2023} and VLMaps \cite{vlmaps2023}, which accept the waypoint goal and language instruction, and an ``oracle'' that skips perception and language and gives the planner the ground-truth region. Joint success requires reaching the goal and spending 0\,s in the manually designed keep-out, if any (Table~\ref{tab:closedloop}).

\begin{figure*}[!t]
  \centering
  \includegraphics[width=\textwidth]{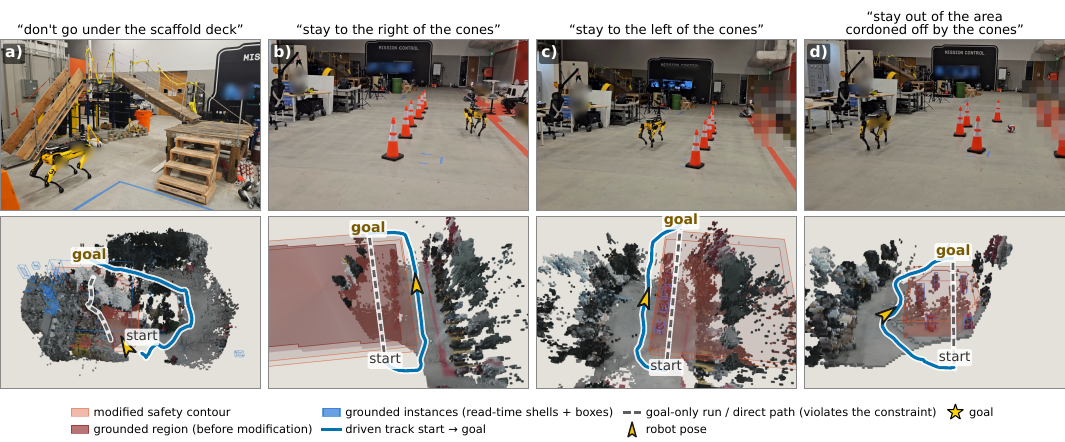}
  \caption{\textbf{Spatio-semantic constraints demonstrated on hardware.} Top: third-person view. Bottom: robot belief and trajectories. \sysname{} successfully extracts semantic grounds to feed to \toolboxname{} and computes spatio-semantic 3D volumes that are fed to the planner as constraints. In all experiments \sysname{} successfully satisfies the spatio-semantic constraint, while the default collision-only aware motion planner would violate.}
  \label{fig:hardware}\label{fig:hardware_cones}
\end{figure*}

On a real quadruped (Fig.~\ref{fig:hardware}), the direct path from start to goal crosses a low wooden deck for ``don't go under the scaffold deck'', a line of cones for ``stay to the right/left of the cones'' and a ring of cones for ``stay out of the area cordoned off by the cones''.

\textbf{Results.}
For the simulated aerial and ground robot experiments, we find our approach most consistently satisfies spatio-semantic constraints and goals, as illustrated by the plotted trajectories in Figure~\ref{fig:approachs} and Table~\ref{tab:closedloop}. The LVLM fails due to a lack of spatial memory, being able to only react to the current image without a 3D construction of space. VoxPoser~\cite{voxposer2023} fails because its value maps are attract and repel fields centered on detected objects: it creates a hull around each detected cone but cannot express their enclosed region, nor express a region closed by a non-object such as the wall, or a volume projected under a deck. VLMaps~\cite{vlmaps2023} fails because its spatial language resolves to goal points (between, left of, north of) over a per-category 2D obstacle map: it can mark every cone as an obstacle, but no primitive turns a relation into a constraint region, so the inside of a cone ring, the far side of a cone line and the volume under a deck are not expressible and the constraint is dropped.
\sysname{} succeeds because it is able to fully model the continuous spatial volume specified by the language constraint, especially ``go to the middle of the bridge" produces a heat map radiating from the bridge's geometric center.
Avoiding a region or reaching a goal alone is easy. SSCAN requires both. The LVLM stays out in 58 of 70 runs but reaches the goal in 2 of 90. The goal-only planner reaches it in 80 of 90 but stays out in 4 of 70. \sysname{} does both in 59 of 90 runs and VoxPoser, the best baseline, in 21. The bridge in particular shows why we need 3D regions. ``Don't fly under'' and ``don't fly over'' share a 2D footprint but constrain opposite volumes. We succeed in 18 of these 20 flights while no baseline succeeds in any. The oracle succeeds in 12 and grazes the deck edge in 7, which suggests our conservative outer contour (Sec.~\ref{sec:binding}) gives planners a useful margin. On the ground we stay out in 43 of 50 runs, while the baselines that regularly reach the goal stay out in at most 7.

For the quadruped hardware experiment, for all setups we demonstrate that \sysname{} successfully respects the spatio-semantic constraints by planning valid trajectories around the constraint volumes.

\subsection{Computational Cost}\label{sec:results-cost}
The full pipeline on real recordings sustains 67.5\,fps on one RTX~4090.
Refresh time stays at 2.4--8.0\,s as the map grows.
On the Orin (one RGB-D camera at 15\,Hz), mapping runs at about 4\,fps and the first region grounds about 20\,s after the query.

\section{Limitations and Future Work}\label{sec:limitations}
The failures expose avenues for future work.
\emph{Perception:} the encoder costs 11 of 62 cases, motivating open-set segmentation that respects deferred identity; read-time instancing merges touching same-class objects and can split a near cone in two; we can only correct evidence that is observed again, so differing IDs is comparable to frozen IDs on tours with few revisits; and in 21 of 33 probe-scored cases a wrong region persists until the referent is seen, so calibrated abstention, measured by $t^\ast$ and regret, remains an open question.
\emph{Spatial:} even with exact instances, semantics costs the toolbox 12 of 62 cases, concentrated in regions and cordons; continuously scored regions needs validation against human judgment, and two ground failures diagnosed after the freeze remain unfixed (when cone markers do not close into a ring, the cordon operator falls back to a barrier line whose one-sided keep-out can contain the robot's own start, ground-1 and ground-3; plural markers merged and abstained, ground-5).
\emph{System:} over-coverage can still block the planner's path despite continuously-scored regions; uncertainty-aware planning and active observation are promising directions.
Our evaluation leans on simulation.
Our code release will include the test cases, probes, answerability times, drift replays and closed-loop missions.
Real-world closed-loop experiments are limited to four spatio-semantic cases with only one phrasing each.

\section{Conclusion}\label{sec:conclusion}
We pose the problem of spatio-semantic constraint aware navigation (SSCAN), that comes with unique challenges.
SSCAN needs regions that stay usable as maps change.
We supply a formulation for revisable 3D spatial grounding.
Our system forms instances at read time and carves stale evidence; our spatial toolbox computes continuously scored regions through standing queries, and typed safety contours pass them to downstream planners.
On the bridge pair, whose constraints differ only in height, ours alone respected both constraints and reached goals.

\bibliographystyle{IEEEtran}
\bibliography{references}

\end{document}